\documentclass[conference,10pt]{IEEEtran}
\IEEEoverridecommandlockouts
\pdfpagewidth=\paperwidth
\pdfpageheight=\paperheight
\usepackage[T1]{fontenc}
\usepackage{amsmath,amssymb}
\usepackage{newtxtext,newtxmath}
\usepackage{cite,booktabs,graphicx,url}
\usepackage{tikz}
\usepackage{hyperref}
\newcommand{\PaperTitle}{Paired Evaluation of Reader- and Question-Level Response Information for Eye-Tracking-Based Reading-Comprehension Prediction}

\newcommand{\OSControlledFinalURGain}{0.3}
\newcommand{\SBControlledFinalURGain}{0.5}
\newcommand{\OSControlledBaselineUTGain}{6.0}
\newcommand{\OSControlledQuestionUTGain}{6.0}
\newcommand{\OSControlledOptionUTGain}{6.0}
\newcommand{\SBControlledBaselineUTGain}{0.5}
\newcommand{\SBControlledLexicalUTGain}{3.2}

\newcommand{\OSQuestionReduction}{5.9}
\newcommand{\OSQuestionReductionInterval}{[4.2, 7.8]}
\newcommand{\OSOptionReduction}{7.3}
\newcommand{\OSOptionReductionInterval}{[5.2, 9.7]}
\newcommand{\SBLexicalReduction}{15.1}
\newcommand{\SBLexicalReductionInterval}{[7.5, 21.9]}

\begin{document}
\title{\PaperTitle}
\author{%
\makebox[\textwidth][c]{%
\begin{tabular}{@{}c@{\hspace{1.0em}}c@{\hspace{1.0em}}c@{\hspace{1.0em}}c@{}}
Hyunsu Go\textsuperscript{*} & Sumin Lee\textsuperscript{*} & Kyeonghun Kim & Subeen Lee \\
\textit{Seoul National University} & \textit{Seoul National University} & \textit{OUTTA} & \textit{Seoul National University} \\
{\fontsize{10}{11}\selectfont hsmail02@snu.ac.kr} & {\fontsize{10}{11}\selectfont cirtuare@snu.ac.kr} & {\fontsize{10}{11}\selectfont kyeonghun.kim@outta.ai} & {\fontsize{10}{11}\selectfont 5584sb@snu.ac.kr}
\end{tabular}}%
\\[1.3ex]
\makebox[\textwidth][c]{%
\begin{tabular}{@{}c@{\hspace{2.5em}}c@{\hspace{2.5em}}c@{}}
Eunseob Choi & Ken Ying-Kai Liao & Nam-Joon Kim\textsuperscript{\dag} \\
\textit{GIST} & \textit{NVIDIA} & \textit{Seoul National University} \\
{\fontsize{10}{11}\selectfont eunseobchoi@gm.gist.ac.kr} & {\fontsize{10}{11}\selectfont kenyingkail@nvidia.com} & {\fontsize{10}{11}\selectfont knj01@snu.ac.kr}
\end{tabular}}%
\\[0.5ex]
{\fontsize{8}{9}\selectfont\textsuperscript{*}Equal contribution; \textsuperscript{\dag}Corresponding author.}%
}
\maketitle
\begin{abstract}
Evaluation protocols for eye-tracking-based reading-comprehension prediction differ in which readers and texts are held out. They also differ in whether training contains correctness labels from other responses by the same reader or to the same question. Reported performance can therefore reflect both current-trial inputs and information from other responses. We use paired comparisons that hold the base predictor and test observations fixed while adding cross-fitted reader or question corrections. On OneStop and SB-SAT, large question-level gains fall to \OSControlledFinalURGain{} and \SBControlledFinalURGain{} AUROC percentage points after inputs that distinguish questions are added. The OneStop reader-level gain remains about six AUROC percentage points across representations. In a prequential evaluation, earlier responses improve pooled AUROC but not within-reader ranking. These differences support reporting current-trial performance separately from performance augmented with other response labels.
\end{abstract}

\section{Introduction}

Eye-tracking models for reading-comprehension prediction are evaluated under regimes that hold out texts, readers, or both~\cite{finegrained,eyebench}. We refer to these settings as unseen text (UT), unseen reader (UR), and unseen reader and text (UB). They differ not only in the held-out unit but also in which correctness labels are available in the outer-training data. UT includes other labeled responses from the test reader, UR includes responses from other readers to the test questions, and UB includes neither. We call information obtained by grouping these labels by reader or question \emph{reader- and question-level response information}. This information is distinct from features of the current trial, including question features constructed without response labels.

Eye-movement models can support adaptive reading interfaces, including prediction of reading errors~\cite{bingel2018}. During a first interaction, prediction can use the current gaze and text alone; later interactions may also use the reader's earlier correctness feedback. These are distinct deployment conditions and should not be evaluated as the same prediction problem.

Prior work has shown that seen-question evaluation can benefit from item properties and response statistics captured by text-only models~\cite{finegrained}. This shows that regime-level scores can reflect item information but does not isolate the additional gain from explicitly using other correctness labels associated with the same reader or question. We address this question with a paired evaluation that holds the selected current-trial predictor and test observations fixed.

We conduct three complementary analyses. First, we use paired comparisons to measure this added gain. Second, we examine how the question-level gain changes after adding inputs that distinguish questions. Third, we use a prequential evaluation within readers to test how earlier responses affect pooled discrimination and within-reader ranking.

\begin{figure*}[!t]
\centering
\input{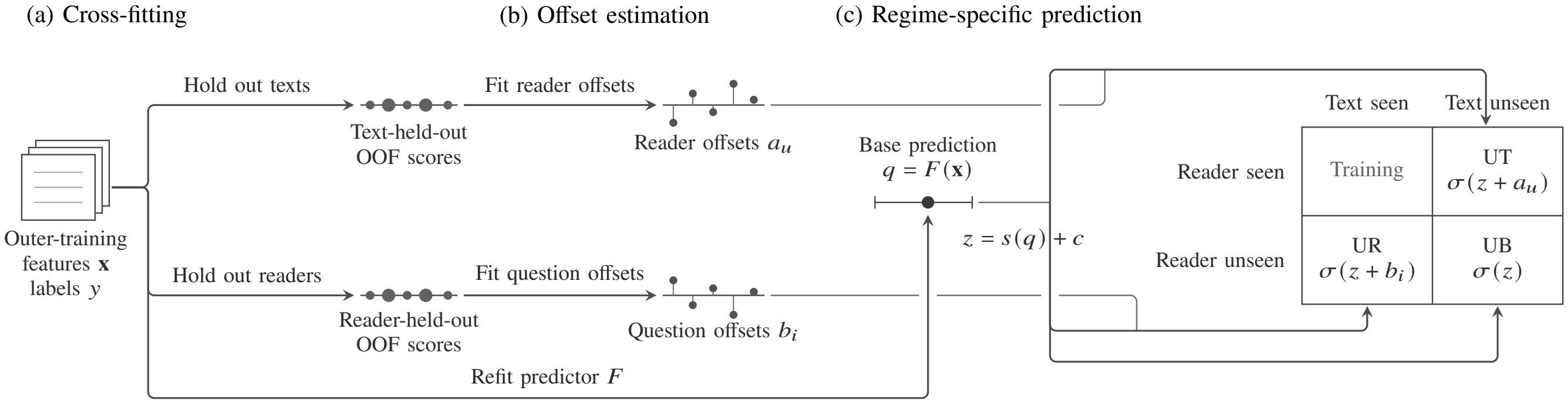}
\caption{Paired evaluation framework. (a) Text-held-out and reader-held-out cross-fitting paths produce OOF scores for outer-training responses. (b) These scores and outer-training labels estimate reader and question offsets. (c) A refitted current-trial base prediction is paired with an augmented prediction that adds the reader offset in UT, the question offset in UR, and neither in UB\@. No outer-test labels are used.}
\label{fig:support}
\end{figure*}

\section{Related Work}

\subsection{Eye-Tracking-Based Comprehension Prediction}

Eye movements have been used to infer language proficiency and reading mistakes~\cite{berzak2018,bingel2018}, as well as overall and question-level reading comprehension~\cite{ahn,beyelstm}. Question-conditioned reading alters fixation locations, so question information can affect gaze features~\cite{malmaud2020}. Fine-grained evaluation has found that text-only baselines can reflect item properties and response statistics and that gaze benefits vary across generalization settings~\cite{finegrained}. EyeBench standardizes evaluation across unseen readers, unseen texts, and their combination~\cite{eyebench}. These studies report regime-level performance; our paired analysis measures the added gain from explicitly grouped response labels within each regime.

\subsection{Modeling Reader- and Question-Level Variation}

Variation across readers and questions is central to Rasch and multilevel response models~\cite{rasch1960,doran2007}. Crossed models have examined student, passage, and question variation in reading comprehension~\cite{miller2014}, while mixed-effects forests and GPBoost combine nonlinear predictors with grouped effects~\cite{gmerf,gpboost}. Target encoding represents repeated categories through regularized target statistics~\cite{miccibarreca2001}, and ordered construction limits leakage from those statistics~\cite{catboost2018}. Out-of-fold (OOF) prediction for a second-stage model is also established in stacked generalization~\cite{wolpert1992}. We use regularized group offsets and OOF predictions to measure the paired gain from grouped response information beyond a fixed base predictor.

\section{Paired Evaluation Framework}

\subsection{Information Available in Each Regime}

For reader $u$ and question $i$, let $y_{ui}\in\{0,1\}$ denote correctness and let $\mathbf{x}_{ui}$ contain the features available for the current trial. Question $i$ belongs to a text group $t(i)$, defined as a complete OneStop article or an SB-SAT story. A base predictor $F$ produces a probability $q_{ui}=F(\mathbf{x}_{ui})$. The input $\mathbf{x}_{ui}$ contains no aggregates of response labels by reader or question.

The outer-training data determine which grouped response information is available. In UT, the reader appears in training and the complete text is held out, so the reader's other responses can be used to estimate a reader offset. In UR, the reader is held out and the question appears in training, so other readers' responses can be used to estimate a question offset. UB provides neither offset. All offsets use only outer-training labels. Availability depends on whether the reader or question appears anywhere in the outer-training set, so the primary evaluation is retrospective rather than chronological.

\subsection{Leakage-Controlled Offset Estimation}

Each offset is estimated from OOF predictions that match the held-out axis of its evaluation regime. Reader offsets use text-held-out predictions to match UT, while question offsets use reader-held-out predictions to match UR\@. In-sample base predictions would let the offsets adapt to errors from a model trained on the same labels. We therefore fit the offsets only from OOF base scores. For each outer-training response, cross-fitting produces
\begin{equation}
 q^{(-T)}_{ui}=F^{[-T(i)]}(\mathbf{x}_{ui}),\qquad
 q^{(-R)}_{ui}=F^{[-R(u)]}(\mathbf{x}_{ui}),
 \label{eq:crossfit}
\end{equation}
where $T(i)$ and $R(u)$ denote the text and reader folds. The first model excludes text fold $T(i)$ and the second excludes reader fold $R(u)$. Cross-fitting uses three folds along the relevant axis within each outer-training set. On SB-SAT, trials that share a scanpath remain in the same fold.

Let $s(q)=\operatorname{logit}(\operatorname{clip}(q,10^{-5},1-10^{-5}))$ and $\ell(y,z)=\log(1+\exp z)-yz$. A shared intercept $c$ and group-specific logit offsets $a_u$ and $b_i$ minimize
\begin{equation}
\begin{aligned}
 \mathcal L={}&\sum_{(u,i)\in\mathcal D}
 \ell\!\left(y_{ui},s(q^{(-T)}_{ui})+c+a_u\right)\\
 &+\sum_{(u,i)\in\mathcal D}
 \ell\!\left(y_{ui},s(q^{(-R)}_{ui})+c+b_i\right)\\
 &+\frac{\lambda_u}{2}\sum_u a_u^2
 +\frac{\lambda_i}{2}\sum_i b_i^2.
\end{aligned}
\label{eq:objective}
\end{equation}
Each response appears once in each regime-matched term. The penalties shrink offsets for groups with limited support. After $F$ is fixed, inner validation selects the penalty pair from $\{0.1,1,10,100\}^2$ by the equal-weight mean of augmented AUROCs in UT, UR, and UB\@. Mean Brier score and fixed pair order break ties. The shared intercept is a global log-odds correction and therefore does not affect AUROC\@. We interpret $a_u$ and $b_i$ only as regularized corrections to the OOF logits, not as psychometric estimates of reader ability or question difficulty.

\subsection{Paired Comparison Within Each Regime}

After selection, $F$ is refitted on the full outer-training set. The augmented predictions are
\begin{equation}
\begin{aligned}
 \widehat p^{\mathrm{UT}}_{ui}&=\sigma\!\left[s(F(\mathbf{x}_{ui}))+c+a_u\right],\\
 \widehat p^{\mathrm{UR}}_{ui}&=\sigma\!\left[s(F(\mathbf{x}_{ui}))+c+b_i\right],\\
 \widehat p^{\mathrm{UB}}_{ui}&=\sigma\!\left[s(F(\mathbf{x}_{ui}))+c\right].
\end{aligned}
 \label{eq:prediction}
\end{equation}
UT uses the reader offset, UR uses the question offset, and UB uses neither. In the retrospective evaluation, each offset is constant within its group. UT therefore preserves within-reader ranking, and UR preserves within-question ranking; only between-group comparisons can change. Because UB adds only the shared intercept, it serves as a check that the base-score ranking is unchanged.

The paired comparison evaluates the base and regime-specific augmented predictions from the same selected $F$ on identical outer-test observations. The target is the performance gain from this prespecified family of grouped logit corrections, conditional on the selected base predictor, rather than the total predictive information in reader or question responses. Fig.~\ref{fig:support} summarizes the estimation and scoring paths.

\section{Experimental Design}

\subsection{Datasets and Input Representations}

We use the 180-participant ordinary-reading (Gathering) subset of OneStop: 9,718 question-response trials from 30 articles with 81.2\% correct responses~\cite{onestop}. SB-SAT contains 1,900 responses from 95 readers and four stories, with 56.3\% correct responses~\cite{ahn}. A text group is a complete article or story; all versions, paragraphs, and questions from that group share a fold. The five question responses associated with each SB-SAT reader--story scanpath also remain grouped.

We evaluate three OneStop feature views: 15 passage-level descriptors, 525 gaze and fixation-aligned linguistic descriptors, and their 540-dimensional concatenation~\cite{onestop,eyebench}. The concatenated view is the baseline for the representation analysis. We add separate unsigned 64-dimensional term-frequency hash vectors for normalized word unigrams and bigrams from the question and answer options, followed by $\ell_2$ normalization. Sorting the normalized option strings before concatenation ensures that neither option index nor source order is encoded.

SB-SAT provides 142 descriptors over six released fixation-sequence channels~\cite{ahn}. This scanpath vector is shared by the five questions for a reader--story pair and contains no question-specific information. We additionally derive 33 lexical descriptors shared across readers. These comprise 16 descriptors each for the passage and question stem (token count, type--token ratio, and seven summaries each of token length and word-frequency surprisal), plus question--passage vocabulary overlap~\cite{wordfreq}. Answer options and aggregates of response labels are not used. All preprocessing is fitted on training rows only.

\begin{figure}[!t]
\centering
\begin{tikzpicture}[x=1cm,y=1cm,font=\scriptsize,
  paneltitle/.style={font=\footnotesize,anchor=west},
  flow/.style={->,>=stealth,draw=black!65,line width=.45pt},
  guide/.style={draw=black!30,line width=.4pt},
  rowlabel/.style={anchor=east,align=right,text=black!82,inner sep=0pt},
  inputcell/.style={draw=black!45,rounded corners=1.2pt,
    minimum width=.92cm,minimum height=.60cm,inner sep=1pt}]

\node[paneltitle] at (-.45,4.02) {(a) Trial construction};

\node[draw=black!45,rounded corners=1.4pt,minimum width=1.42cm,
  minimum height=.72cm] at (.82,3.28) {};
\draw[blue!58!black,line width=.52pt]
  (.28,3.34) -- (.55,3.52) -- (.82,3.23) -- (1.09,3.47) -- (1.36,3.18);
\foreach \x/\y in {.28/3.34,.55/3.52,.82/3.23,1.09/3.47,1.36/3.18}{
  \fill[blue!58!black] (\x,\y) circle (.034);
}
\node[text=blue!48!black] at (.82,2.70) {$\mathbf g_{us}$};

\draw[flow] (1.58,3.28) -- (2.10,3.28);
\draw[guide] (2.10,3.28) -- (7.42,3.28);
\foreach \x/\q in {2.75/1,3.85/2,4.95/3,6.05/4,7.15/5}{
  \draw[flow] (\x,3.28) -- (\x,3.45);
  \draw[black!52,fill=white] ({\x-.30},3.45) rectangle ({\x+.30},3.95);
  \draw[black!42] ({\x+.13},3.95) -- ({\x+.30},3.78) -- ({\x+.13},3.78) -- cycle;
  \node at (\x,3.68) {Q\q};
}

\begin{scope}[yshift=-2mm]
\node[paneltitle] at (-.45,2.48) {(b) Input representations};
\foreach \x/\q in {2.75/1,3.85/2,4.95/3,6.05/4,7.15/5}{
  \node[text=black!68] at (\x,2.15) {Q\q};
}
\draw[guide] (2.28,1.96) -- (7.58,1.96);

\node[rowlabel] at (2.12,1.45) {Scanpath input\\$\mathbf g_{us}$};
\node[rowlabel] at (2.12,.56) {$+$ lexical descriptors\\$[\mathbf g_{us};\mathbf z_i]$};

\foreach \x in {2.75,3.85,4.95,6.05,7.15}{
  \node[inputcell] at (\x,1.45) {};
  \draw[blue!58!black,line width=.45pt]
    ({\x-.27},1.46) -- ({\x-.135},1.60) -- (\x,1.38)
    -- ({\x+.135},1.56) -- ({\x+.27},1.34);
}

\foreach \x/\a/\b/\c in {2.75/.12/.27/.18,3.85/.25/.14/.31,4.95/.18/.32/.11,6.05/.30/.20/.15,7.15/.14/.22/.30}{
  \node[inputcell] at (\x,.56) {};
  \draw[blue!58!black,line width=.45pt]
    ({\x-.40},.57) -- ({\x-.265},.71) -- ({\x-.13},.49)
    -- ({\x+.00},.67) -- ({\x+.10},.45);
  \draw[black!18,line width=.35pt] ({\x+.14},.30) -- ({\x+.14},.82);
  \draw[black!58,line width=1.15pt] ({\x+.21},.35) -- ({\x+.21},{.35+\a});
  \draw[black!58,line width=1.15pt] ({\x+.30},.35) -- ({\x+.30},{.35+\b});
  \draw[black!58,line width=1.15pt] ({\x+.39},.35) -- ({\x+.39},{.35+\c});
}
\end{scope}
\end{tikzpicture}
\caption{SB-SAT trial construction and inputs. The reader--story gaze vector $\mathbf g_{us}$ is repeated for Q1--Q5; the lower row appends passage- and question-level lexical descriptors $\mathbf z_i$. The descriptors are shared across readers and exclude answer options and response-label aggregates.}
\label{fig:data}
\end{figure}
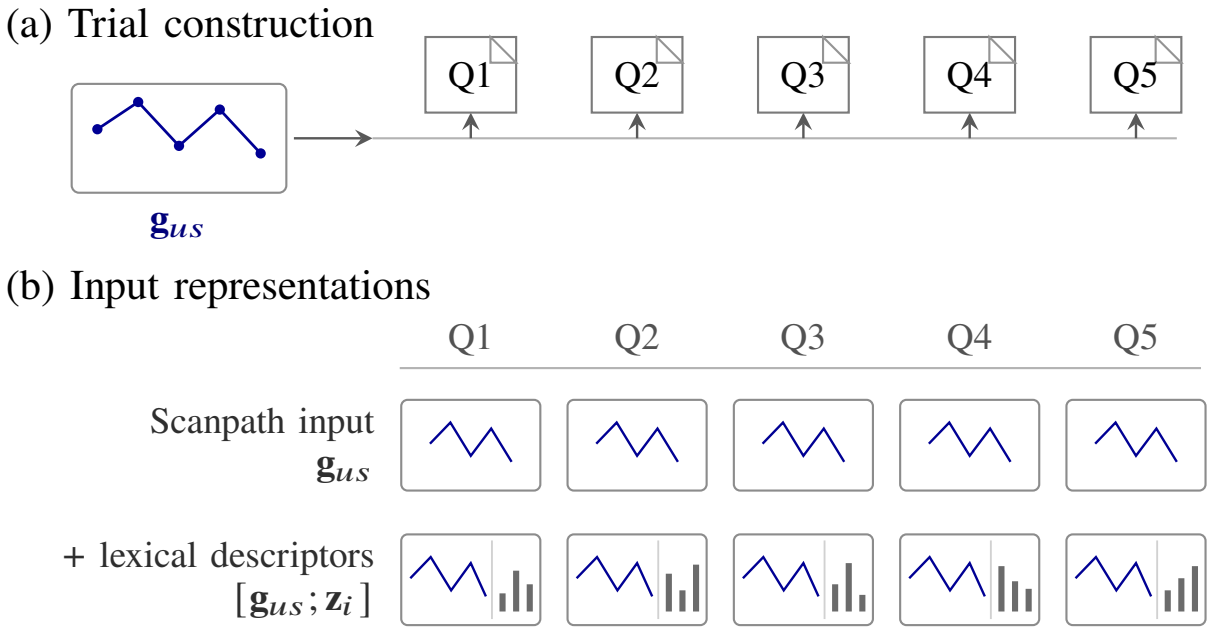

\subsection{Nested Reader-by-Text Evaluation}

Reader and text identifiers are assigned to five folds per axis on OneStop and four on SB-SAT without using response labels. Their Cartesian products yield 25 and 16 outer splits. For split $(r,t)$, training excludes every row in reader fold $r$ or text fold $t$; test rows belong to at least one held-out fold. This common intersection training set keeps $F$ fixed across regimes, making each gain conditional on the crossed training rule. The absolute scores are therefore not estimates from conventional regime-specific refits. Test trials and available offsets differ by regime. With $K$ folds per axis, each trial is scored once in UB and $K-1$ times in UT and UR, making split-level estimates dependent.

We use a three-by-three inner Cartesian evaluation within each outer-training set. The same grouping rules are used for inner and outer splits, and all preprocessing is fitted only on the corresponding training rows.

The equal-weight mean of inner-split AUROC across UT, UR, and UB first selects the feature view and an RF or ExtraTrees configuration using only base predictions~\cite{breiman,geurts}. For each model family, the search includes six prespecified depth, leaf-size, feature-fraction, and class-weight configurations with 256 trees. A shallow balanced RF with 1,000 trees is also included. Across three OneStop views and two SB-SAT views, this yields 39 and 26 primary candidates; only these candidates enter Table~\ref{tab:main} base selection. After the base predictor is fixed, the same inner splits select the offset penalties by the augmented-AUROC criterion described in the evaluation framework. Brier score~\cite{brier1950} and a fixed candidate order break ties in base selection. Neither selection step uses outer-test performance~\cite{cawley}.

Table~\ref{tab:input} reports a controlled representation analysis with a smaller common candidate set. Its baselines are the 540-dimensional OneStop joint view and the 142-dimensional SB-SAT scanpath view. OneStop adds a question hash and then an option hash; SB-SAT adds the lexical descriptors. Every arm uses the same two candidates: RF and ExtraTrees with 32 trees, depth 12, minimum leaf size 5, and feature fraction 0.5. Within each outer-training set, the equal-weight mean of base AUROC across UT, UR, and UB selects the family before inner validation selects the offset penalties. The primary and controlled analyses share their split assignments but not their candidate sets, so absolute AUROC values are not compared across Tables~\ref{tab:main} and~\ref{tab:input}.

\begin{table}[!t]
\centering
\caption{Mean outer-split AUROC with the primary feature sets (equal split weight). $\Delta$ compares base and augmented predictions; intervals are conditional on saved predictions. NE marks an interval not estimable under the valid-replicate rule. UB is omitted because no group offset can change its AUROC ranking.}
\label{tab:main}
\footnotesize
\begin{tabular*}{\columnwidth}{@{\extracolsep{\fill}}llccc@{}}
\toprule
Dataset & Regime & Base AUROC & $\Delta$ (pp) & \shortstack[c]{95\% bootstrap\\interval (pp)}\\
\midrule
OneStop & UT & 0.561 & +5.9 & [3.0, 9.0]\\
        & UR & 0.621 & +7.8 & [5.5, 10.2]\\
\midrule
SB-SAT  & UT & 0.564 & +1.0 & NE\\
        & UR & 0.542 & +15.3 & [7.2, 22.6]\\
\bottomrule
\end{tabular*}

\end{table}

\subsection{Prequential Evaluation Within Readers}

A prequential evaluation~\cite{dawid1984} orders OneStop trials within each reader by participant-specific trial index. For each trial, a model trained after excluding every row associated with the trial's reader or text provides a frozen base prediction. The reader correction follows the regularized logit-offset form used for the reader branch in Eq.~\eqref{eq:objective}, but is fitted only to responses from that reader with smaller trial indices. The current label is added to the reader record only after the prediction is made. We evaluate trials with at least ten earlier responses and report all four prespecified penalties without selecting among them. Mean within-reader AUROC equally weights readers with both outcomes in the evaluated subset; pooled AUROC measures overall discrimination. A 5,000-replicate reader-cluster bootstrap preserves each sampled reader's observations and order.

\subsection{Metrics, Uncertainty, and Robustness}

UT and UR are the primary regime-specific endpoints because a reader or question offset is available only in those regimes. UB serves as a rank-invariance check because no response offset is available. Interpretation focuses on the regime-specific $\Delta$AUROC\@.

Because outer-split results are dependent, we do not treat them as independent replications~\cite{cvvariance}. A 2,000-replicate reader-by-text bootstrap of saved predictions measures sensitivity to the sampled readers and texts~\cite{pigeonhole}. Reader and text identifiers are sampled independently with replacement, and each saved prediction is weighted by the product of their sampling multiplicities. Representation contrasts use the same multiplicities for every arm and compare their paired $\Delta$AUROC values. This bootstrap conditions on the fitted predictions and does not include model-refitting uncertainty. We report an interval only when at least 1,000 replicates retain defined AUROC for the evaluated regime.

Robustness checks compare alternative objectives and OOF constructions, SB-SAT reader partitions and model families, and the official OneStop folds~\cite{eyebench}.

\section{Results}

\subsection{Paired Gain Across Regimes}

All four UT/UR $\Delta$AUROC point estimates are positive (Table~\ref{tab:main}). Bootstrap intervals conditional on the saved predictions exclude zero for both OneStop regimes and SB-SAT UR; the SB-SAT UT interval is not estimable under the valid-replicate rule.

\subsection{Sensitivity to Inputs That Distinguish Questions}

\begin{table}[!t]
\centering
\caption{Controlled nested analysis (percentage points; equal split weight). $\Delta$UR and $\Delta$UT are the gains from the question and reader offsets. Reduction is the decrease in $\Delta$UR from the dataset baseline; intervals use the paired reader-by-text bootstrap. All arms use the same RF/ExtraTrees candidates and base-first selection.}
\label{tab:input}
\footnotesize
\begingroup
\setlength{\tabcolsep}{4.5pt}
\begin{tabular*}{\columnwidth}{@{\extracolsep{\fill}}llcccc@{}}
\toprule
Dataset & Arm & $\Delta$UR & $\Delta$UT & \shortstack[c]{$\Delta$UR\\reduction} & \shortstack[c]{95\% bootstrap\\interval}\\
\midrule
OneStop & Joint baseline & +7.7 & +\OSControlledBaselineUTGain & -- & --\\
        & + question hash & +1.8 & +\OSControlledQuestionUTGain & \OSQuestionReduction & \OSQuestionReductionInterval\\
        & + option hash & +\OSControlledFinalURGain & +\OSControlledOptionUTGain & \OSOptionReduction & \OSOptionReductionInterval\\
\midrule
SB-SAT  & Scanpath & +15.6 & +\SBControlledBaselineUTGain & -- & --\\
        & + lexical descriptors & +\SBControlledFinalURGain & +\SBControlledLexicalUTGain & \SBLexicalReduction & \SBLexicalReductionInterval\\
\bottomrule
\end{tabular*}
\endgroup

\end{table}

Table~\ref{tab:input} reports how much question-level gain remains after inputs that distinguish questions are added. The remaining gain is at most 0.5 pp in the final arm of each dataset, and the paired bootstrap intervals for both baseline-to-final reductions exclude zero. The OneStop reader-level gain remains near 6 pp across its three arms.

\subsection{Prequential Evaluation Within Readers}

\begin{figure}[!t]
\centering
\begin{tikzpicture}[
  x=1.45cm,y=.27cm,
  font=\scriptsize,
  axis/.style={draw=black!70,line width=.45pt},
  guide/.style={draw=black!18,line width=.35pt},
  err/.style={draw=black!65,line width=.55pt},
  pooledmark/.style={circle,draw=black!82,fill=black!82,inner sep=0pt,minimum size=3.2pt},
  withinmark/.style={rectangle,draw=black!72,fill=white,line width=.55pt,inner sep=0pt,minimum size=3.2pt}
]

\foreach \yy in {-6,-3,0,3,6}{
  \draw[guide] (.55,\yy) -- (4.45,\yy);
  \node[anchor=east] at (.48,\yy) {\yy};
}
\draw[axis] (.55,-8) -- (.55,8);
\draw[axis] (.55,0) -- (4.45,0);

\foreach \xx/\lab in {1/{0.1},2/{1},3/{10},4/{100}}{
  \draw[axis] (\xx,-.18) -- (\xx,.18);
  \node[anchor=north] at (\xx,-8.15) {\lab};
}
\node at (2.5,-10.45) {Offset penalty $\lambda$};
\node[rotate=90] at (-.05,0) {$\Delta$AUROC (pp)};

\foreach \xx/\yy/\lo/\hi in {
  .91/5.24/3.29/7.25,
  1.91/4.43/2.78/6.12,
  2.91/2.23/1.44/3.05,
  3.91/.47/.31/.64}{
  \draw[err] (\xx,\lo) -- (\xx,\hi);
  \draw[err] ({\xx-.05},\lo) -- ({\xx+.05},\lo);
  \draw[err] ({\xx-.05},\hi) -- ({\xx+.05},\hi);
  \node[pooledmark] at (\xx,\yy) {};
}

\foreach \xx/\yy/\lo/\hi in {
  1.09/-6.23/-7.26/-5.23,
  2.09/-4.73/-5.58/-3.87,
  3.09/-1.75/-2.37/-1.15,
  4.09/-.29/-.43/-.16}{
  \draw[err] (\xx,\lo) -- (\xx,\hi);
  \draw[err] ({\xx-.05},\lo) -- ({\xx+.05},\lo);
  \draw[err] ({\xx-.05},\hi) -- ({\xx+.05},\hi);
  \node[withinmark] at (\xx,\yy) {};
}

\node[pooledmark] at (3.12,7.15) {};
\node[anchor=west] at (3.30,7.15) {Pooled};
\node[withinmark] at (3.12,5.70) {};
\node[anchor=west] at (3.30,5.70) {Within reader};

\end{tikzpicture}
\caption{Prequential $\Delta$AUROC relative to the base predictor on OneStop. Points show changes in pooled AUROC and in the equal-reader mean of within-reader AUROC; bars are 95\% reader-cluster bootstrap intervals. All four penalties were prespecified.}
\label{fig:prequential}
\end{figure}
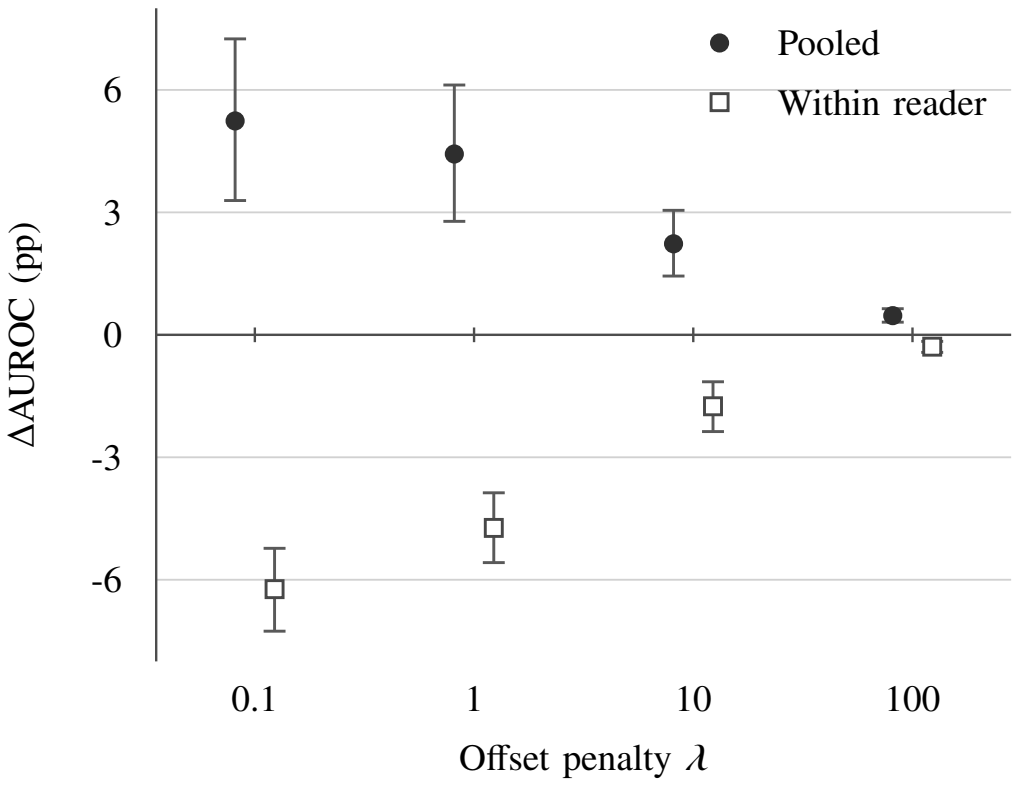

Across all four penalties, pooled $\Delta$AUROC is positive and mean within-reader $\Delta$AUROC is negative on the 7,918 OneStop trials with at least ten earlier responses (Fig.~\ref{fig:prequential}). The pooled improvement is not accompanied by better ranking among trials from the same reader.

\subsection{Robustness Checks}

The paired gain remains positive across all nine combinations of SB-SAT reader partition and model family and across all ten official OneStop UT/UR fold comparisons. Relative to the primary construction, the alternative OOF constructions and separate objectives differ by at most 0.5 pp, with intervals that include zero.

\section{Discussion and Limitations}

The paired analysis separates current-trial prediction from prediction augmented with correctness information from other training responses. This distinction is relevant to gaze-enabled reading assistance, where prediction before feedback differs from adaptation based on earlier feedback~\cite{bingel2018}. Reporting the two separately avoids attributing response-based gains to current-trial sensing. The crossed evaluation is retrospective; only the prequential evaluation imposes temporal order.

In the controlled comparison, the remaining question-level gain becomes small after inputs that distinguish questions are added. Because questions recur across readers in UR, textual and lexical features may identify a question as well as encode its content. The reduction therefore cannot be attributed specifically to semantic content, and it does not establish unseen-question generalization. On SB-SAT, the added descriptors include both passage- and question-level features.

In contrast, the OneStop reader-level gain persists across the controlled input arms. In the prequential analysis, pooled AUROC increases but mean within-reader AUROC does not. This pattern is consistent with a reader-level shift in predicted correctness that mainly affects comparisons across readers, rather than rankings among trials from one reader.

The estimand is conditional on the specified logit corrections and the tree-based predictors evaluated here; other models may use the same labels differently. The representation analysis uses a smaller candidate set, and temporal order is available only for reader responses. The SB-SAT UT point estimate is descriptive: with only four stories, too few text-resampling replicates retain defined AUROC for an interval. Official-fold analyses use the same cohort, the bootstrap conditions on saved predictions, and external generalization remains untested.

\section{Conclusion}

Regime-level scores can reflect both current-trial inputs and explicit grouped response information. The question-level gain becomes small after inputs that distinguish questions are added, whereas the reader-level gain appears in pooled rather than within-reader comparisons. Reporting current-trial performance separately from performance augmented with other response labels makes this distinction explicit.

\section*{Acknowledgment}

This work was supported by the SNU Student-Directed Education Undergraduate
Research Program through Seoul National University (2026). This work was supported by the IITP AI Semiconductor Program and the ANCHOR Program, funded by the Korean government and the Seoul Metropolitan Government (IITP-2023-RS-2023-00256081; 2026-ANCHOR-01-110).

\section*{Code Availability}

\begingroup
\raggedright
The analysis code is publicly available at
\url{https://github.com/gohyunsu/paired-reading-response-information}.
\par
\endgroup

\bibliographystyle{IEEEtran}
\bibliography{references}
\end{document}